\documentclass[letterpaper]{article} 
\usepackage{aaai2027}  
\usepackage[hyphens]{url}  
\usepackage{graphicx} 
\usepackage{natbib}  
\usepackage{caption} 
\usepackage{amsmath}
\usepackage{amssymb}
\usepackage{amsfonts}
\usepackage{mathtools}
\usepackage{bm}
\usepackage{booktabs}
\usepackage{multirow}
\usepackage{array}
\usepackage{colortbl}
\usepackage{makecell}
\usepackage{tabularx}
\usepackage{algorithm}
\usepackage{algorithmic}

\usepackage{newfloat}
\usepackage{listings}
\DeclareCaptionStyle{ruled}{labelfont=normalfont,labelsep=colon,strut=off} 
\floatstyle{ruled}
\newfloat{listing}{tb}{lst}{}
\floatname{listing}{Listing}

\graphicspath{{Figures/}}

\title{What Should an Embodied Policy Model Remember? \\ Learning Policy-Sufficient Memory for Non-Markovian Robotic Control}
\author{
    Junyang Shu\textsuperscript{\rm 1,2,3},
    Yongtao Wang\textsuperscript{\rm 1,2,3}\corresponding
}
\affiliations{
    \textsuperscript{\rm 1}Wangxuan Institute of Computer Technology, Peking University, China\\
    \textsuperscript{\rm 2}Beijing Academy of Artificial Intelligence\\
    \textsuperscript{\rm 3}VGI Labs Co., Ltd.\\
    jyshu25@stu.pku.edu.cn, wyt@pku.edu.cn
}

\begin{document}
\raggedbottom

\maketitle

\begin{abstract}
Robotic manipulation often requires acting on
information no longer visible in the current observation, such as object-state
changes, failed attempts, or completed subtasks. Existing policies approximate
this dependence with short histories, fixed action chunks, or retrieved
episodes, but do not directly learn a fixed-capacity online state optimized for
action prediction. We propose Policy-Sufficient Memory (PSM), a jointly
trainable module that treats memory as a compact policy-conditioning state
rather than a full-history cache. PSM uses learnable event queries to extract
event tokens from multimodal encoder features, matches them to fixed-size
memory slots, and
updates each slot with a learned mixture of keep, write, accumulate, and forget
operators anchored by a learnable empty-memory state. The key advantage is that
PSM lets the policy learn what to remember and how to update memory from the
standard robot-learning objective itself, while maintaining a fixed
inference-time memory footprint,
avoiding external episode banks, and requiring no task-specific memory labels.
On RMBench, PSM raises the total average success rate of Diffusion Policy
from 5.8\% to 26.6\% and that of Mem-0 from 39.2\% to 48.2\%.
Mem-0+PSM achieves the highest total average among the evaluated methods and
the best result on six of nine tasks. In real-world evaluation, PSM improves
the average success rate from 19.2\% to 27.5\%. These results
demonstrate the potential of learned policy-sufficient memory to support 
effective decision-making in memory-dependent manipulation.
The project repository is at \url{https://github.com/VDIGPKU/PSM}.
\end{abstract}

\begin{figure*}[t]
\centering
\includegraphics[width=\textwidth]{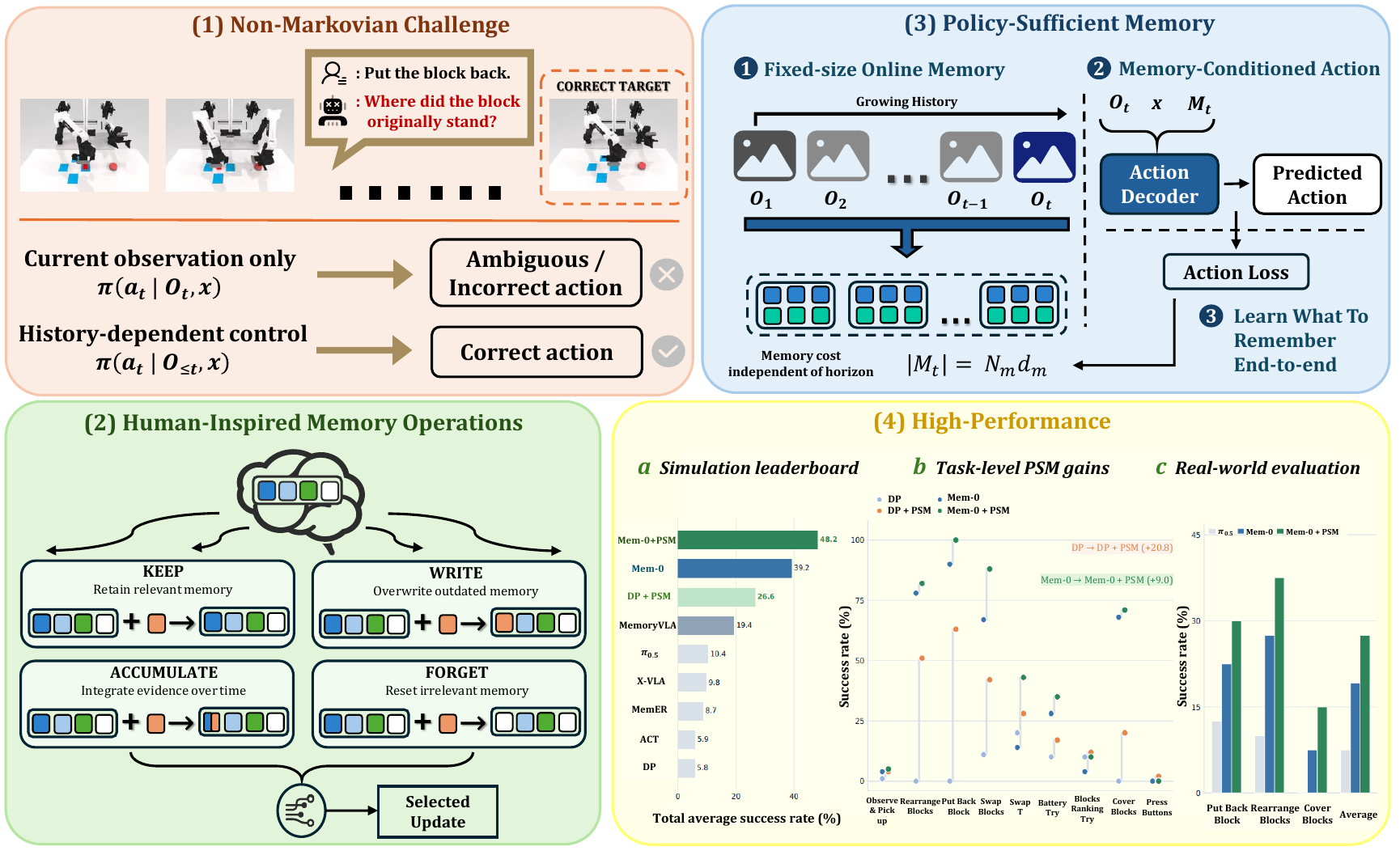}
\caption{\textbf{Overview of PSM.} (1) Memory-dependent
manipulation is non-Markovian because current observations can omit
task-critical past events. (2) PSM uses human-inspired keep, write,
accumulate, and forget operations to update its memory. (3) It maintains a
fixed-size policy-conditioning state and learns its memory dynamics end to end
from action prediction. (4) PSM improves simulated and real-world
memory-dependent manipulation.}
\label{fig:teaser}
\end{figure*}
\section{Introduction}

Embodied policy models are increasingly expected to solve manipulation tasks in
which action prediction depends on information accumulated over time. In many
robotic settings, the current observation alone does not determine the correct
action. A policy may need to remember which object has already been moved,
whether a target has appeared before, whether a previous attempt succeeded, or
which subtask has been completed. These dependencies make the control problem
non-Markovian from the perspective of the instantaneous observation. Building
policies that retain task-relevant information is therefore important for
long-horizon manipulation and real-world deployment under partial
observability~\cite{kaelbling1998planning,lauri2022pomdps}.

Recent policies have advanced visuomotor control through action chunking and
generative action prediction~\cite{zhao2023aloha,chi2023diffusion}, while
vision-language-action (VLA) models scale policy learning with multimodal models
and broad robot data~\cite{brohan2022rt1,brohan2023rt2,kim2024openvla,octo2024,black2024pi0}.
These policies commonly condition on the current observation, a short history,
or a fixed action chunk. Memory-oriented approaches instead extend temporal
context through multi-frame modeling, retrieval, or explicit memory
structures~\cite{li2025cronusvla,sridhar2025memer,shi2025memoryvla,torne2026mem,liu2025trackvlapp}.
Related work also uses value or critic signals to identify consequential moments
within trajectories~\cite{amin2025pi06,shu2025rftf,zhai2025vlac}, reinforcing
that a small subset of observations may remain relevant far beyond the local
control window. However, selecting such evidence online and maintaining it in a
bounded state remain open design choices.
This progress raises a central question: what should an embodied policy model
remember, and how should that memory be maintained during online execution?

We study this question in memory-dependent robotic manipulation. Given a task
instruction and a stream of observations, the policy must produce actions while
maintaining only a bounded internal state. The goal is not to reconstruct the full
interaction history, but to retain information sufficient for current and
future decisions. This setting requires the memory mechanism to filter
task-relevant events from high-dimensional perception, support different forms
of temporal dependency such as preservation, overwriting, accumulation, and
forgetting, and remain compatible with existing base policies without storing
the full history. These requirements couple representation and update: the
policy must decide both which perceptual changes constitute memorable events
and how each event should modify its existing state.

To address these challenges, we propose PSM, a
modular memory mechanism for non-Markovian embodied control that is jointly
trained with the base policy. The core insight is that an embodied policy does
not need a complete record of the past; it needs a compact latent state that
preserves information sufficient for action prediction. PSM maintains a
fixed-size memory matrix that is updated online and
provided as an additional conditioning signal to the base policy. It first
extracts a small set of event tokens from multimodal encoder features through
query-based event abstraction, using them as a bottleneck before updating memory.
It then updates memory slots with operator-gated dynamics over keep, write,
accumulate, and forget operations, including a learnable empty-memory state for
reset. The module is trained jointly with the base policy under the original
robotic-learning objective, without task-specific memory supervision.

Unlike multi-frame methods, PSM does not expand the input with a fixed history;
unlike retrieval-based methods, it requires no external episode bank at
inference. Its operator-gated dynamics also expose distinct memory behaviors
while being learned end to end. PSM therefore provides a bounded memory
state whose storage cost is independent of episode length and which can be jointly
optimized with different base policies.

We evaluate PSM on RMBench~\cite{chen2026rmbench}, a benchmark for
memory-dependent robotic manipulation, and further test it on real hardware. In
simulation, PSM raises the total average success rate from 5.8\% to 26.6\% with
Diffusion Policy and from 39.2\% to 48.2\% with Mem-0. The resulting
Mem-0+PSM model attains the best success rate on six of nine tasks. Component
ablations support the evaluated memory components; on the dual-arm AgileX
PiPER, PSM raises the real-world average from 19.2\% to 27.5\%.

In summary, our contributions are:
\begin{itemize}
    \item We formulate memory-dependent manipulation through policy-sufficient
    memory: a bounded latent state for non-Markovian control.
    \item We introduce PSM, combining query-based event abstraction with
    learnable operator-gated updates over fixed-size memory slots.
    \item Simulation experiments demonstrate gains with both Diffusion Policy and Mem-0,
    while real-world evaluation confirms PSM's improvements on three physical tasks.
\end{itemize}

\section{Related Work}

\subsection{Embodied Policy Learning and VLA Models}

Robot manipulation policies have progressed from learned visuomotor control
toward language-conditioned, multi-task, and generalist policy learning. Early
work showed that visual feedback policies can be trained end-to-end for
manipulation and scaled with deep reinforcement
learning~\cite{levine2016end,kalashnikov2018qtopt}. Later methods introduced stronger
task conditioning through language, object grounding, and multimodal prompts,
including BC-Z, CLIPort, PerAct, and
VIMA~\cite{jang2022bcz,shridhar2021cliport,shridhar2022peract,jiang2022vima}. Recent
sequence and generative policies further improve action prediction: Behavior
Transformer models multimodal behavior cloning~\cite{shafiullah2022bet}, ACT
predicts temporally extended action chunks~\cite{zhao2023aloha}, and Diffusion
Policy formulates visuomotor control as conditional action
generation~\cite{chi2023diffusion}. In parallel, generalist agents and
VLA models connect visual observations, language, and robot actions at larger
scale, from Gato and PaLM-E to RT-1, RT-2, OpenVLA, Octo, and
$\pi_0$~\cite{reed2022gato,driess2023palme,brohan2022rt1,brohan2023rt2,kim2024openvla,octo2024,black2024pi0}.
Large robot datasets such as BridgeData V2 and Open X-Embodiment further enable
cross-task and cross-embodiment learning~\cite{walke2023bridgedata,openx2023}.
These models provide strong base policies, but their temporal conditioning is
often limited to the current observation, a short history, or fixed action
chunks. PSM is complementary to them. It augments a base policy with bounded,
online-updated memory rather than replacing the policy architecture.

\subsection{Memory and Temporal Context}

Temporal dependency has been widely studied through recurrent state, attention,
and external memory. LSTM and GRU networks introduced gated recurrent updates
for sequence modeling~\cite{hochreiter1997lstm,cho2014learning}, sequence-to-sequence
models use learned context states for variable-length
inputs~\cite{sutskever2014sequence}, and Transformers use attention over token
sequences~\cite{vaswani2017attention}. Explicit neural memory has also been
explored in Neural Turing Machines, Memory Networks, End-to-End Memory Networks,
and Differentiable Neural
Computers~\cite{graves2014neural,weston2014memory,sukhbaatar2015endtoend,graves2016hybrid}.
Long-context models extend the usable context through segment recurrence,
compressed memory, or
retrieval~\cite{dai2019transformerxl,rae2020compressive,khandelwal2020generalization,wu2022memorizing}.
These mechanisms motivate learnable memory, but they do not directly specify
what information should be retained for robotic action prediction~\cite{kaelbling1998planning,lauri2022pomdps}.

In robotic policies, temporal context is commonly introduced by stacking recent
observations, predicting action chunks, retrieving past experience, or adding
explicit memory structures. Multi-frame and local-context methods improve
short-horizon stability but remain tied to a manually chosen temporal
window~\cite{zhao2023aloha,chi2023diffusion,li2025cronusvla}. Retrieval and episodic
memory methods, such as MemER and MemoryVLA, expose the policy to information
beyond the current observation, but often rely on stored histories, retrieval
rules, or external memory banks at inference
time~\cite{sridhar2025memer,shi2025memoryvla}. Hierarchical and task-oriented memory
systems, including MEM and TrackVLA++, organize memory at multiple semantic or
temporal scales for VLA models and embodied
tracking~\cite{torne2026mem,liu2025trackvlapp}. PSM targets a different point in this
design space. It maintains a fixed-size latent memory matrix updated online by
learned event abstraction and operator-gated memory dynamics, making the memory
state policy-sufficient and bounded while remaining compatible with different
base policies through joint training.

\section{Preliminaries}

We consider memory-dependent control with task instruction $\mathbf{x}$,
observation $\mathbf{o}_t$, and expert action $\mathbf{a}^{\star}_t$, and let
$\mathcal{H}_t=(\mathbf{x},\mathbf{o}_{\leq t})$ denote the causal history
available at time $t$. PSM maintains $N_m$ memory slots of dimension $d_m$,
written as
$\mathbf{M}_t=[\mathbf{m}_{t,1},\ldots,\mathbf{m}_{t,N_m}]^{\top}\in
\mathbb{R}^{N_m\times d_m}$. PSM parameters are denoted by $\Theta$, and the
base-policy parameters by $\Omega$. Specifically, $\Theta$ includes the
empty-memory state, event queries, attention modules, and memory-update
parameters, whereas $\Omega$ includes the multimodal encoder, input-construction
module, and action decoder. Each episode starts from a learnable empty-memory
matrix:
\begin{equation}
\mathbf{M}_0 \coloneqq \mathbf{M}_{\phi}
=[\mathbf{m}_{\phi,1},\ldots,\mathbf{m}_{\phi,N_m}]^{\top}
\in\mathbb{R}^{N_m\times d_m},
\label{eq:memory-init}
\end{equation}
where $\mathbf{M}_{\phi}$ is shared across episodes and optimized with
$\Theta$. At time $t$, the base encoder produces
$\mathbf{Z}_t=f_{\mathrm{enc}}(\mathbf{o}_t,\mathbf{x})
=[\mathbf{z}_{t,1},\ldots,\mathbf{z}_{t,L}]^{\top}
\in\mathbb{R}^{L\times d_z}$. PSM seeks a recursively updated state that
approximates the target history-conditioned action distribution:
\begin{equation}
\begin{aligned}
\mathbf{M}_t
&=F_{\Theta}(\mathbf{M}_{t-1},\mathbf{Z}_t),\\
p^{\star}(\mathbf{a}_t\mid\mathcal{H}_t)
&\approx\pi_{\Omega}(\mathbf{a}_t\mid
\mathbf{o}_t,\mathbf{x},\mathbf{M}_t),
\end{aligned}
\label{eq:psm-policy}
\end{equation}
where $p^{\star}$ denotes the expert's history-conditioned action distribution.
Rather than reconstructing or repeatedly encoding $\mathbf{o}_{\leq t}$, the
policy receives only the current observation and the updated memory. Its memory
state has $\dim(\operatorname{vec}(\mathbf{M}_t))=N_m d_m$ scalar dimensions,
which is constant with respect to episode length.
This state is policy-sufficient in an operational sense. It is not trained to
preserve all past observations, but only to retain information that reduces the
downstream action-prediction loss. The fixed capacity creates an explicit
information bottleneck, requiring the update function to trade off newly
observed evidence against content that remains useful from earlier steps.
Below, we instantiate $F_{\Theta}$ with event abstraction and operator-gated
dynamics, and train it jointly with the base policy.

\section{Method}
\begin{figure*}[t]
\centering
\includegraphics[width=\textwidth]{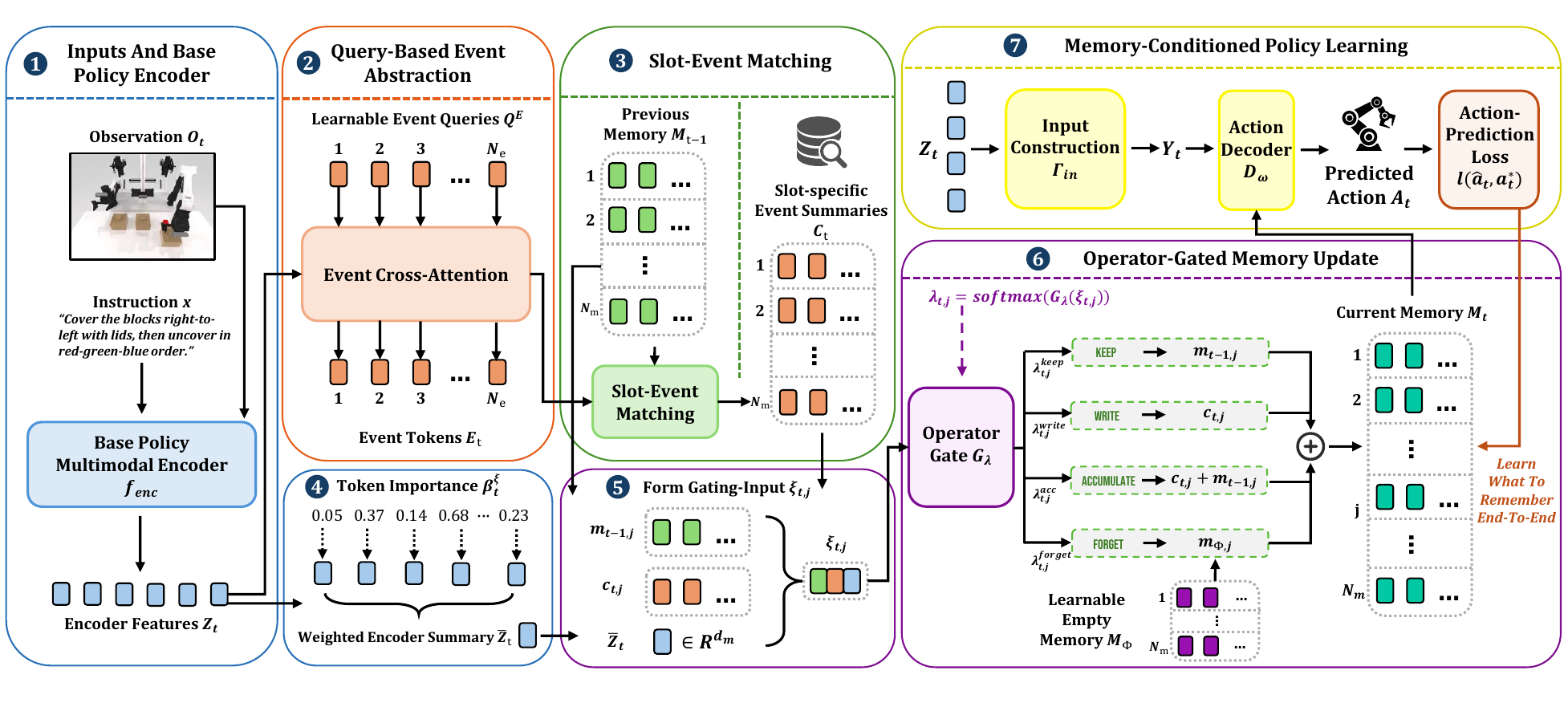}
\caption{\textbf{Framework of PSM.} At each time step, the
base policy encodes the current observation and instruction into multimodal
features. Learnable event queries extract compact event tokens, which are
matched to the previous memory slots. A slot-wise gate mixes keep, write,
accumulate, and forget candidates to produce the updated fixed-size memory.
The action decoder is conditioned jointly on the base-policy representation and
the updated memory; all modules are optimized end to end using the original
action-prediction loss.}
\label{fig:framework}
\end{figure*}

Figure~\ref{fig:framework} illustrates the complete PSM workflow, from
multimodal event abstraction and slot-wise memory updates to
memory-conditioned action decoding.
The design follows two constraints imposed by online robotic control. First, 
the memory state cost must remain fixed in size as the episode grows; 
otherwise, it is fundamentally incompatible with long-horizon tasks. Second, its
content should be optimized for the policy objective rather than for
reconstructing observations or satisfying hand-authored memory labels. PSM
therefore learns both the representation written into memory and the dynamics
that transform it over time.

\subsection{Query-Based Event Abstraction}

PSM compresses multimodal encoder features into event-level abstractions before
updating memory. Directly writing all encoder tokens would preserve substantial
perceptual redundancy and make the memory update depend on the encoder sequence
length. Instead, PSM maintains a bank of learnable event queries
\begin{equation}
\mathbf{Q}^{E}
=[\mathbf{q}^{E}_1,\ldots,\mathbf{q}^{E}_{N_e}]^{\top}
\in \mathbb{R}^{N_e\times d_q},
\label{eq:event-queries}
\end{equation}
shared across time steps. Cross-attention extracts event tokens from the
encoder features:
\begin{equation}
\mathbf{E}_t
= \operatorname{CrossAttn}^{E}(\mathbf{Q}^{E},\mathbf{Z}_t,\mathbf{Z}_t)
\in \mathbb{R}^{N_e\times d_e}.
\label{eq:event-extraction}
\end{equation}
Here $\mathbf{E}_t=[\mathbf{e}_{t,1},\ldots,\mathbf{e}_{t,N_e}]^{\top}$ and
$N_e\ll L$. In Eq.~\eqref{eq:event-extraction}, the learned queries attend to
encoder tokens as keys and values, so each event token selectively pools
multimodal evidence. The resulting bottleneck is intended to retain
policy-relevant changes, such as object-state transitions, action completions, and task
stage switches, instead of copying the full perceptual stream into memory.
Unlike fixed temporal pooling, these queries are shared across time but applied
to the current multimodal features at every step. They can therefore respond to
events occurring at different episode positions while keeping the number of
candidate memory updates constant. This separation also prevents the memory
slots from attending independently to every high-dimensional encoder token.

The previous memory slots then query these events to obtain slot-specific
summaries:
\begin{equation}
\mathbf{C}_t
= \operatorname{CrossAttn}^{S}(\mathbf{M}_{t-1},\mathbf{E}_t,\mathbf{E}_t)
\in \mathbb{R}^{N_m\times d_m}.
\label{eq:slot-event-attention}
\end{equation}
Writing $\mathbf{C}_t=[\mathbf{c}_{t,1},\ldots,\mathbf{c}_{t,N_m}]^{\top}$,
$\mathbf{c}_{t,j}$ summarizes the events relevant to slot $j$. Because the
previous slot serves as the query, its current content determines which new
events it reads. Different slots can therefore specialize in different
historical cues rather than sharing a single global summary. Slot-event matching
also provides the subsequent gate with aligned inputs: the previous state and the new
evidence that is most relevant to that state.
Together, the two attention stages decouple perceptual abstraction from memory
assignment. Event queries first determine which changes in the current input are
potentially relevant, whereas memory slots determine where that evidence should
be incorporated given the retained history. This avoids forcing one attention
map to perform both roles and keeps the number of slot updates fixed.

\subsection{Operator-Gated Memory Dynamics}

PSM updates each slot through four candidate operators and a learned gate. This
separates common memory behaviors while allowing their use to be inferred from
data rather than prescribed for particular task stages. Since the gating
decision depends on both slot-local evidence and the current observation, PSM
scores each encoder token with a learned scalar function
$r_{\xi}:\mathbb{R}^{d_z}\rightarrow\mathbb{R}$ and normalizes the scores:
\begin{equation}
\boldsymbol{\beta}^{\xi}_t
=\operatorname{softmax}\!\left(
[r_{\xi}(\mathbf{z}_{t,\ell})]_{\ell=1}^{L}\right)
\in \Delta^{L-1},
\label{eq:token-importance}
\end{equation}
where $\Delta^{K-1}$ denotes the probability simplex over $K$ elements. The
resulting weights produce a compact encoder summary
\begin{equation}
\bar{\mathbf{z}}_t
\coloneqq\sum_{\ell=1}^{L}\beta^{\xi}_{t,\ell}\mathbf{z}_{t,\ell}
\in\mathbb{R}^{d_z}.
\label{eq:encoder-summary}
\end{equation}
The gate input is
$\boldsymbol{\xi}_{t,j}\coloneqq[\mathbf{m}_{t-1,j};\mathbf{c}_{t,j};
\bar{\mathbf{z}}_t]\in\mathbb{R}^{2d_m+d_z}$, combining the previous slot, its
attended event, and a global encoder summary. The event summary already lies in
the memory-slot space and can therefore replace or be added to the previous
state. Moreover, the
$j$-th learnable empty slot $\mathbf{m}_{\phi,j}$ provides a canonical reset
state instead of an uninformative zero vector.

\begin{samepage}
With the operator pool
$\mathcal{P}=\{\mathrm{keep},\mathrm{write},\mathrm{acc},\mathrm{forget}\}$,
the four candidates are
\begin{align}
\mathbf{h}^{\mathrm{keep}}_{t,j}
&\coloneqq \mathbf{m}_{t-1,j},
\label{eq:op-keep}
\\
\mathbf{h}^{\mathrm{write}}_{t,j}
&\coloneqq \mathbf{c}_{t,j},
\label{eq:op-write}
\\
\mathbf{h}^{\mathrm{acc}}_{t,j}
&\coloneqq \mathbf{m}_{t-1,j}+\mathbf{c}_{t,j},
\label{eq:op-acc}
\\
\mathbf{h}^{\mathrm{forget}}_{t,j}
&\coloneqq \mathbf{m}_{\phi,j}.
\label{eq:op-forget}
\end{align}
\end{samepage}

The candidates respectively preserve existing content, overwrite it with the
current event, accumulate new evidence, or reset irrelevant content to the
learned empty state. For each slot, the gate predicts
\begin{equation}
\boldsymbol{\lambda}_{t,j}
=\operatorname{softmax}\!\left(G_{\lambda}(\boldsymbol{\xi}_{t,j})\right)
\in\Delta^{3}.
\label{eq:operator-gate}
\end{equation}
The next slot state is then a learned mixture of the candidate states:
\begin{equation}
\mathbf{m}_{t,j}
\coloneqq \sum_{\rho\in\mathcal{P}}
\lambda^{\rho}_{t,j}\mathbf{h}^{\rho}_{t,j},
\label{eq:gated-memory-update}
\end{equation}
Here $G_{\lambda}:\mathbb{R}^{2d_m+d_z}\rightarrow\mathbb{R}^{4}$ is an
affine gate. Since $\boldsymbol{\lambda}_{t,j}\in\Delta^3$, the update is a
differentiable convex combination, allowing action-prediction gradients to
learn when each slot should preserve, replace, integrate, or reset information.
The operators cover distinct temporal requirements: keep preserves persistent
cues, write replaces state, accumulate integrates repeated evidence, and forget
removes obsolete content. The soft gate permits interpolation without discrete
supervision. Repeated application of Eq.~\eqref{eq:gated-memory-update} yields
an inspectable recurrent transition: the operators constrain candidate
construction, while the gate adapts their mixture to the task, slot content,
and current event.

\subsection{Memory-Conditioned Policy Learning}

The base policy constructs its decoder representation as
$\mathbf{Y}_t=\Gamma_{\mathrm{in}}(\mathbf{Z}_t)$. PSM supplies the updated
memory as an additional condition:
\begin{equation}
\hat{\mathbf{a}}_t\coloneqq D_{\omega}(\mathbf{Y}_t,\mathbf{M}_t).
\label{eq:action-decoding}
\end{equation}
Here $\Gamma_{\mathrm{in}}$ is the base policy's input-construction module and
$D_{\omega}$, $\omega\subseteq\Omega$, is its action decoder. This interface preserves
the base policy's input and action interfaces while injecting memory only at the decoder,
making PSM applicable to different base-policy architectures. We
introduce no task-specific memory objective. The base policy can therefore retain
its original observation, instruction, and action parameterization, while PSM
acts only as an additional source of temporally aggregated context. For a
dataset $\mathcal{D}$ of expert episodes
$\tau=(\mathbf{x},\{(\mathbf{o}_t,\mathbf{a}^{\star}_t)\}_{t=1}^{T_\tau})$,
we minimize
\begin{equation}
\mathcal{L}_{\mathrm{PSM}}(\Omega,\Theta)
\coloneqq \frac{1}{\sum_{\tau\in\mathcal{D}}T_\tau}
\sum_{\tau\in\mathcal{D}}\sum_{t=1}^{T_\tau}
\ell(\hat{\mathbf{a}}_t,\mathbf{a}^{\star}_t).
\label{eq:loss-objective}
\end{equation}
The loss $\ell$ is the base policy's original action-prediction objective, such
as the denoising loss for Diffusion Policy, and gradients update both $\Omega$
and $\Theta$. Consequently, PSM requires neither memory labels nor an auxiliary
objective that prespecifies what should be stored. The memory is reinitialized
with $\mathbf{M}_{\phi}$ at each episode boundary, and gradients through the
episode train the empty state, event abstraction, and operator gates jointly.

Training must nevertheless preserve the temporal order in which memory evolves.
Following RMBench, we traverse complete episodes rather than independently
sampled fixed-horizon chunks, and use episodes as the unit of shuffling across
devices. This protocol exposes the model to dependencies spanning distant time
steps while maintaining the causal updates required at deployment. It also
matches inference, where each update can depend only on the previous memory and
the current encoder features. Consequently, the base policy receives a
fixed-size condition at every step and does not need to re-encode an expanding
observation history.

\begin{table*}[t]
\centering
\renewcommand{\arraystretch}{0.95}
\setlength{\tabcolsep}{3pt}
\scriptsize
\caption{RMBench benchmark results. Bold indicates the best result and
underlining indicates the second-best result; tied zero-valued entries are not
emphasized. For PSM rows, values in parentheses in the Total average column
denote absolute percentage-point gains over the corresponding base policies.
}
\resizebox{\textwidth}{!}{%
\begin{tabular}{lcccccccccc}
\toprule
Method & \makecell{Observe and \\Pick Up} & \makecell{Rearrange\\ Blocks} & \makecell{Put Back \\Block} & \makecell{Swap\\ Blocks}  & \makecell{Swap \\T} & \makecell{Battery\\ Try}  & \makecell{Blocks\\ Ranking Try} & \makecell{Cover\\Blocks} & \makecell{Press\\ Button} & \textit{\makecell{Total\\ average}} \\
\midrule
DP~\cite{chi2023diffusion} & 1\% & 0\% & 0\% & 11\% & 20\% & 10\% & \underline{10\%} & 0\% & 0\% & 5.8\%\\
ACT~\cite{zhao2023aloha} & 1\% & 29\% & 0\% & 2\% & 2\% & 19\% & 0\% & 0\% & 0\% & 5.9\%\\
MemER~\cite{sridhar2025memer} & \underline{7\%} & 17\% & 0\% & 14\% & 7\% & 27\% & 0\% & 6\% & 0\% & 8.7\% \\
X-VLA~\cite{zheng2025xvla} & \textbf{9\%} & 13\% & 18\% & 16\% & 3\% & 26\% & 1\% & 2\% & 0\% & 9.8\%\\
$\pi_{0.5}$~\cite{physicalintelligence2025pi05} & \textbf{9\%} & 13\% & 11\% & 24\% & 15\% & 16\% & 6\% & 0\% & 0\% & 10.4\%\\
MemoryVLA~\cite{shi2025memoryvla} & 0\% & 22\% & 50\% & 17\% & 9\% & 25\% & \textbf{12\%} & 40\% & 0\% & 19.4\%\\
Mem-0~\cite{chen2026rmbench} & 4\% & \underline{78\%}\textsuperscript{\dag} & \underline{90\%} & \underline{67\%} & 14\% & \underline{28\%} & 4\%\textsuperscript{\dag} & \underline{68\%} & 0\% & \underline{39.2\%}\\
\rowcolor{blue!12}
DP + PSM (Ours) & 4\% & 51\% & 63\% & 42\% & \underline{28\%} & 17\% & \textbf{12\%} & 20\% & \textbf{2\%} & 26.6\% {\scriptsize(+20.8)} \\
\rowcolor{blue!12}
Mem-0 + PSM (Ours) & 5\% & \textbf{82\%} & \textbf{100\%} & \textbf{88\%} & \textbf{43\%} & \textbf{35\%} & \underline{10\%} & \textbf{71\%} & 0\% & \textbf{48.2\%} {\scriptsize(+9.0)} \\

\bottomrule

\end{tabular}%
}
\footnotesize{\textsuperscript{\dag}Daggered Mem-0 results were reproduced and used as matched baselines for jointly trained Mem-0+PSM; the remaining baseline results follow RMBench.}
\label{benchmark:rmbench}
\end{table*}

\newcommand{\componentablationbody}{%
\begingroup
\renewcommand{\arraystretch}{0.95}%
\setlength{\tabcolsep}{4pt}%
\scriptsize
\resizebox{\linewidth}{!}{%
\begin{tabular}{lccccc}
\toprule
Variant & \makecell{Put Back\\Block} & \makecell{Swap\\Blocks} &
\makecell{Battery\\Try} & Avg. & Drop (pp) \\
\midrule
Mem-0 (base policy) & 90\% & 67\% & 28\% & 61.7\% & 12.7 \\
Full PSM & \textbf{100\%} & \textbf{88\%} & 35\% & \textbf{74.3\%} & -- \\
w/o learnable empty memory & 94\% & 80\% & 33\% & 69.0\% & 5.3 \\
w/o event abstraction & 96\% & 78\% & \textbf{36\%} & 70.0\% & 4.3 \\
Accumulate-only update & 91\% & 73\% & 30\% & 64.7\% & 9.7 \\
w/o accumulate operator & 96\% & 83\% & 33\% & 70.7\% & 3.6 \\
\bottomrule
\end{tabular}%
}
\endgroup
}

\section{Experiments}
\subsection{Experimental Setup}
\subsubsection{Simulation and Real-World Benchmarks}
We evaluate PSM on RMBench~\cite{chen2026rmbench}, which contains nine dual-arm
non-Markovian manipulation tasks spanning different levels of Task Memory
Complexity. Successful execution requires retaining task-relevant events that
are absent from the current observation, making the benchmark a direct test of
compact policy memory. Task Memory Complexity characterizes the minimum amount
of past task-relevant information needed for optimal decisions, covering both a
single persistent cue, denoted $M(1)$, and sequences of changing intermediate
states, denoted $M(n)$.
We additionally evaluate three tasks on a dual-arm AgileX PiPER platform with
two 6-DoF manipulators, yielding 12 total arm DoFs for coordinated
bimanual manipulation.

\subsubsection{Implementation Details}
PSM uses $N_m=32$ memory slots and $N_e=16$ event queries, with
$d_m=d_e=2048$. This configuration adds only 110M parameters to the base policy.
For each task, each model is trained on 50 demonstration trajectories. We integrate PSM into
Mem-0 and Diffusion Policy (DP). For Mem-0+PSM, we use a batch size of
$8\times32$, an initial learning rate of $10^{-5}$, and approximately 192 A100
GPU-hours per task. For DP+PSM, we use a batch size of 128, an initial learning
rate of $10^{-4}$, and approximately 30 A100 GPU-hours per task. The learning
rate schedules terminate at $10^{-6}$ for Mem-0+PSM and at zero for DP+PSM. In both
cases, PSM is trained jointly with the base policy using its original
robotic-learning objective, without task-specific memory supervision.

\begin{table}[!t]
\centering
\caption{Component ablation of PSM on three RMBench tasks using Mem-0
as the base policy. Drop is measured in percentage points from the full model;
the accumulate-only variant retains only the additive update, whereas w/o
accumulate removes this candidate from the operator pool.}
\label{benchmark:component-ablation}
\componentablationbody
\end{table}

\subsection{Simulated Evaluation}
For the simulated RMBench evaluation, each reported success rate is computed
over 100 runs with distinct random seeds. Table~\ref{benchmark:rmbench}
reports the results. Non-memory baselines average 5.8--10.4\%, while
memory-augmented baselines reach higher averages in some cases but remain
uneven across memory requirements. For example, Mem-0 is strong on Rearrange
Blocks and Put Back Block, whereas MemoryVLA attains the highest baseline
success rate on Blocks Ranking Try, suggesting that different mechanisms
capture different subsets of task history.

Adding PSM raises DP from 5.8\% to 26.6\%, a gain of 20.8 percentage points, and
improves it on all nine tasks. The largest gains occur on tasks such as Put Back
Block, Rearrange Blocks, and Swap Blocks, where early object states determine
later actions. With Mem-0, PSM increases the average from 39.2\% to 48.2\%,
and Mem-0+PSM achieves the highest total average among the evaluated methods
and the best success rate on six tasks.
Improvements with both a memory-free and a memory-based policy indicate that
PSM's benefits are not restricted to a particular base-policy architecture.

\subsection{Ablation Studies}
We conduct component ablations on the Mem-0+PSM model using three representative
RMBench tasks: Put Back Block, Swap Blocks, and Battery Try. These tasks
cover object-state, temporal, and trial-dependent memory. As shown in
Table~\ref{benchmark:component-ablation}, replacing the learnable empty state
with a fixed initialization and removing event abstraction reduce the full
model average from 74.3\% to 69.0\% and 70.0\%, respectively, 
indicating that both components contribute to average performance.
The learned empty state provides a task-adaptive
reference for initialization and reset, while event abstraction filters
decision-relevant evidence before writing to memory. For the operator ablation,
we remove the four-way gate and retain only accumulate operator. This
conventional update of the previous state with new evidence yields the largest
drop, to 64.7\%, but remains close to the 61.7\% Mem-0 reference. The result
supports learned selection among distinct update behaviors rather than reliance
on a single additive rule. Conversely, removing only accumulate operator while
retaining keep, write, and forget reduces the average to 70.7\%, a 3.6-point
drop. Thus, accumulation contributes to the full model, but the substantially
larger degradation of the accumulate-only variant indicates that it is the
diversity of gated update behaviors, rather than additive accumulation alone,
that provides most of the benefit.

\begin{figure}[t]
\centering
\includegraphics[width=0.94\columnwidth]{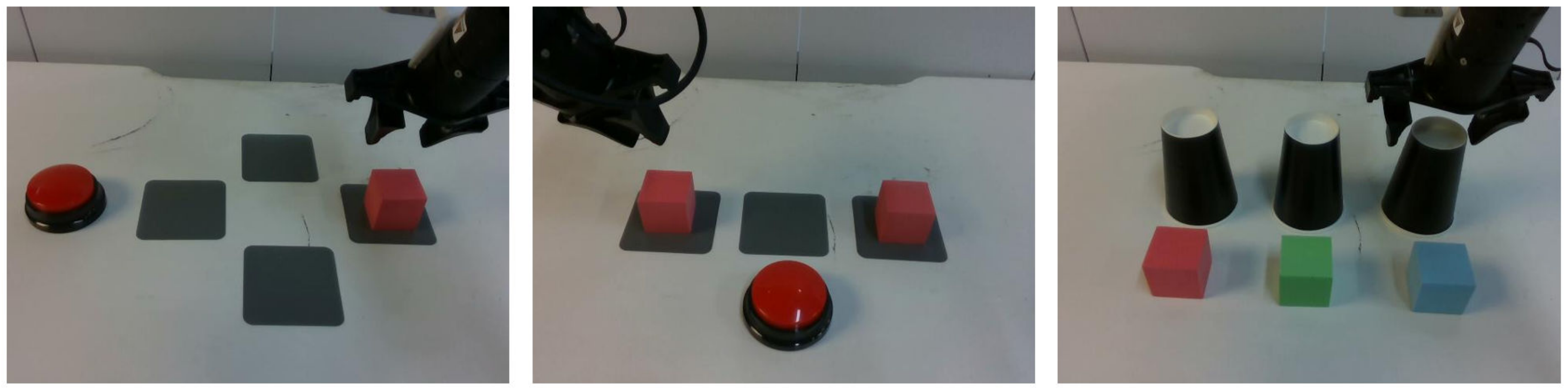}
\caption{\textbf{Real-world RMBench tasks:} Put Back Block, Rearrange Blocks,
and Cover Blocks from left to right.}
\label{fig:realworld-tasks}
\end{figure}

\begin{figure*}[!t]
\centering
\includegraphics[width=\textwidth]{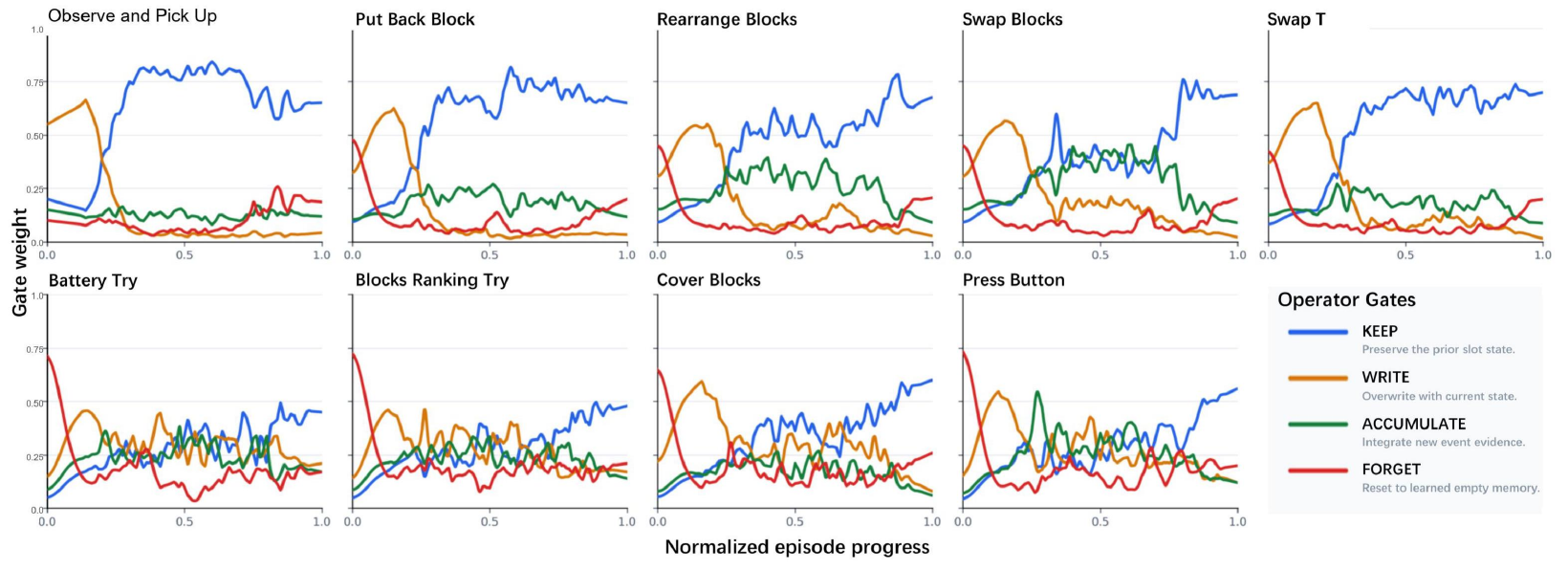}
\caption{\textbf{Operator-gate dynamics on successful RMBench rollouts.}
We use Mem-0+PSM for all tasks except Press Button, for which we use DP+PSM.}
\label{fig:operator-gates}
\end{figure*}

\subsection{Real-World Evaluation}
We independently train and evaluate each policy on the dual-arm AgileX PiPER
platform using 50 real-world demonstration trajectories per task. We use the
same simulation hyperparameters, except that A100 GPUs are replaced with H100s.
Each policy is evaluated over 40 trials per task.
Table~\ref{tab:realworld} shows that PSM yields the best performance on all
three tasks and improves the average success rate from 19.2\% to 27.5\%. The
gains are 7.5 percentage points on Put Back Block, 10.0
points on Rearrange Blocks, and 7.5 points on Cover Blocks, consistent with the
simulated finding that PSM provides useful temporal state beyond the current
observation.

\subsection{Qualitative Analysis of Operator-Gated Memory Dynamics}
Figure~\ref{fig:operator-gates} visualizes relative gate weights along
successful task executions. The resulting dynamics qualitatively reveal how
PSM updates memory over the course of an episode. In $M(1)$
tasks, high early write weights encode initial cues, and subsequent keep
weights preserve them.
In $M(n)$ tasks, planning-induced subtask transitions produce intermediate
write peaks rather than a fixed periodic pattern. Because the learnable empty
state can encode task-level priors, a high early forget weight reflects
stabilization around this state before episode-specific evidence arrives rather
than indiscriminate erasure. Overall, the learned updates track both cue
persistence and evolving subtask structure.

\subsection{Failure Case Analysis.}
Inspection of failed rollouts suggests that many failures occur even when the 
base policy retains the required historical cues, reflecting limitations in its 
manipulation precision. In Battery Try, grasping errors can cause a
battery to slip off the work surface. In Blocks Ranking Try, block swaps often
terminate away from the specified target positions. These cases distinguish memory
adequacy from execution quality, which means preserving the correct task
state does not guarantee geometrically accurate actions.

A second bottleneck is high-level planning. Because the training data include
subtask instructions, Mem-0+PSM relies on the planning module to supply the
correct subtask sequence at inference. On Press Button, incorrect counting
yields a wrong press instruction, which cannot be repaired by faithfully
retaining it. By contrast, DP+PSM does not use this planning module and attains
2\% success, whereas Mem-0+PSM remains at 0\%. Although both rates are low, this
contrast illustrates how planning errors can dominate memory updates. Thus,
unsuccessful rollouts should be attributed jointly to memory, planning, and
control.

\begin{table}[t]
\centering
\renewcommand{\arraystretch}{0.85}
\setlength{\tabcolsep}{4pt}
\scriptsize
\caption{Real-world RMBench results on the dual-arm \mbox{AgileX PiPER} platform.
Bold indicates the best success rate.}
\label{tab:realworld}
\begin{tabularx}{\columnwidth}{@{}>{\raggedright\arraybackslash}p{0.30\columnwidth} >{\centering\arraybackslash}X >{\centering\arraybackslash}X >{\centering\arraybackslash}X@{}}
\toprule
Task & $\pi_{0.5}$ & Mem-0 & \makecell{\textbf{Mem-0 +}\\\textbf{PSM (Ours)}} \\
\midrule
Put Back Block & 12.5\% & 22.5\% & \textbf{30.0\%} \\
Rearrange Blocks & 10.0\% & 27.5\% & \textbf{37.5\%} \\
Cover Blocks & 0.0\% & 7.5\% & \textbf{15.0\%} \\
\midrule
\textit{Average} & 7.5\% & 19.2\% & \textbf{27.5\%} \\
\bottomrule
\end{tabularx}
\end{table}

\FloatBarrier

\section{Conclusion}

This work studies memory-dependent robotic manipulation, in which accurate action
prediction requires retaining task-relevant information beyond the current
observation. PSM treats memory as a bounded policy-conditioning state rather
than a cache of the full history. Query-based event abstraction extracts
task-relevant signals, and operator-gated updates learn when to retain, replace,
accumulate, or forget them directly from the action-prediction objective. This
design augments both memory-free and memory-based policies without task-specific
memory supervision. Across nine simulated RMBench tasks, PSM raises the total
average success rate of Diffusion Policy from 5.8\% to 26.6\% and that of Mem-0
from 39.2\% to 48.2\%, yielding the highest total-average success rate among
the evaluated methods.
Improvements with both a memory-free
and a memory-based policy indicate that PSM is not tied to one architecture.
A real-world evaluation on the AgileX PiPER further shows gains on physical
memory-dependent tasks.
Together, these results suggest that what an embodied policy model should 
remember should be learned by the policy itself.

\section*{Acknowledgments}
This work was supported by the Beijing Major Science and Technology Project under Contract No. Z261100000226036.

\bibliography{aaai2027}


\end{document}